\documentclass[11pt]{article}
\usepackage{acl}
\usepackage{times}
\usepackage{latexsym}
\usepackage[T1]{fontenc}
\usepackage[utf8]{inputenc}
\usepackage{microtype}
\usepackage{inconsolata}
\usepackage{graphicx}
\usepackage{booktabs}
\usepackage{multirow}
\usepackage{xcolor}
\usepackage{url}
\usepackage{xspace}
\newcommand{\rtt}{\textsc{RealTimeTurn}\xspace}
\newcommand{\bc}{BC\xspace}
\newcommand{\waita}{WAIT\xspace}
\newcommand{\speaka}{SPEAK\xspace}

\title{RealTimeTurn: An Inspectable Real-Time System for Multiparty Turn-Taking via Causal Floor Awareness and Action Selection}

\author{
\textbf{Rutherford A. Patamia\textsuperscript{1}},
\textbf{Tianyuan Liu\textsuperscript{1}},
\textbf{Ye Zhu\textsuperscript{2}},
\textbf{Akan Cosgun\textsuperscript{3}}, \\
\textbf{Wei Luo\textsuperscript{1}}, 
\textbf{Ming Liu\textsuperscript{1}} \\[0.5em]
\textsuperscript{1}School of Information Technology, Deakin University,
Melbourne, VIC, Australia \\
\textsuperscript{2}Frontier AI Limited, Hong Kong SAR \\
\textsuperscript{3}Arm, Cambridge, United Kingdom \\[0.4em]
\texttt{\{r.patamia,tianyuan.liu,wei.luo,m.liu\}@deakin.edu.au}
}

\begin{document}
\raggedbottom
\maketitle

\begin{abstract}
In multiparty conversations, a voice agent must determine whether to remain silent, acknowledge a speaker, or take the floor based on the audio context. Previous research has primarily focused on turn-taking predictions in two-party dialogues; however, accurate speech forecasts alone do not dictate appropriate agent actions. We introduce \rtt, an inspectable real-time system for causal multiparty floor awareness and action selection. Every 100~ms, a future-activity predictor estimates participants' speech activity up to 2~s ahead (AUPRC: 0.823 on AMI English and 0.855 on AliMeeting Mandarin), while an action policy selects \waita, BACKCHANNEL (\bc), or \speaka{} for silent participants. Across 44 held-out meetings, a support-aligned policy (SA Policy) improves macro-F1 over a gradient-boosted policy (GB Policy) under plausibility-filtered evaluation (0.369 vs.\ 0.329; paired difference 0.040, 95\% CI $[0.018, 0.061]$), reducing cut-ins and false starts by 71\% and 76\%, respectively. However, the legacy corpus-event evaluation reverses this ranking. A blind bilingual study of 120 clips found no reliable overall difference in perceived appropriateness (SA minus GB: $-0.29$, 95\% CI $[-0.80, 0.21]$), motivating retention of the GB Policy for the demonstration. Through replay, live microphone, and hybrid modes, \rtt{} exposes predictions, uncertainty, actions, and latency, making the gap between predictive accuracy and action quality inspectable.
\end{abstract}

\section{Introduction}
In multiparty conversations, silence does not necessarily indicate that the floor is open for new speakers; a participant might be pausing, another could be entering, or a listener may be actively acknowledging the current speaker. For a voice agent, the decision to wait, provide backchannel responses, or speak must be made quickly as conversational opportunities arise. This decision relies on the dynamic interactions among several participants. Recent benchmarks highlight challenges in turn coordination for real-time voice agents \citep{shih2026mpbench,mathur2026mptb}, which is crucial for meeting assistants and spoken agents that need to engage without unnecessarily interrupting others.

Speech activity projection for turn-taking has largely focused on dyadic dialogue \citep{ekstedt2022vap}, with recent extensions to three or more speakers \citep{elmers2025triadic,qi2026muvap}. However, projecting future speech activity does not by itself establish when an artificial participant should act \citep{skantze2025general}, and full-duplex voice agents that detect errors often fail to interrupt in time \citep{kuan2026mib}. Consequently, we explore three interrelated questions: how effectively causal participant-level forecasts characterise multiparty activities; how action-policy supervision and evaluation criteria influence both automatic and human assessments; and whether these computations can be performed and examined in real time.

\begin{figure*}[t]
  \centering
  \includegraphics[width=0.96\textwidth]{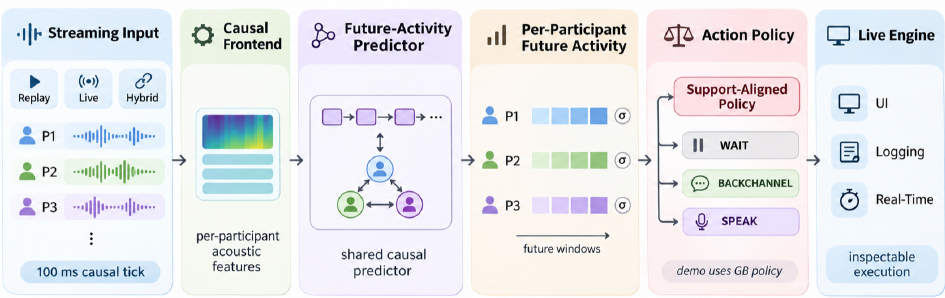}
  \caption{\rtt{} architecture: causal participant-level projections feed an action policy every 100~ms. SA adds targeted \waita{} supervision; the live demo uses GB.}
\label{fig:architecture}
\end{figure*}

Our contributions include: (1) \rtt{} (Figure~\ref{fig:architecture}), a live research system exposing speech activity projections, uncertainty and action selections; (2) a speaker-exchangeable causal future-activity predictor (FA Predictor), trained across English and Mandarin meetings and coupled to participant-relative action policies; and (3) a support-aligned supervision scheme (SA Policy) compared against the gradient-boosted policy (GB Policy) on 44 held-out meetings, complemented by blind human evaluation. Automatic evaluation reveals a reversal in policy rankings depending on the reference-event definition, while human ratings did not establish a reliable difference in perceived appropriateness. The demonstration therefore retains the GB Policy.

\section{Related Work}
Previous work on turn-taking focuses on predicting human behaviour. Voice Activity Projection (VAP) predicts future speech activity from causal audio without manual turn-taking labels \citep{ekstedt2022vap}, while multilingual training addresses cross-language transfer \citep{inoue2024multilingual}. Triadic VAP \citep{elmers2025triadic} and MuVAP, which incorporates face tracks \citep{qi2026muvap}, extend prediction to multiparty settings, focusing on shift/hold and next-speaker tasks. TurnGPT \citep{ekstedt2020turngpt} and response-conditioned prediction \citep{jiang2023response} incorporate linguistic cues but require transcripts. These approaches characterise what participants are likely to do rather than when an agent should act.
Action-selection studies address this distinction through different formulations. Robot floor-entry models combine audio with head pose, gaze or task context in specific two-user robotic settings \citep{johansson2015opportunities,abbo2026multiparty}. Speak-or-stay-silent prediction makes binary decisions at detected pauses \citep{bhagtani2026speak}, while role-conditioned streaming speech models integrate multiparty assistant behaviour within a single model \citep{mitra2026adaptive}. \rtt{} bridges these two strands by projecting speech activity for up to five speaker-exchangeable participants and selecting \waita, \bc or \speaka{} every 100~ms from audio-only projections. It exposes each computational stage for inspection and assesses action selections through automatic and human evaluations alongside timing measurements. These studies inform our design rather than serve as directly comparable numerical baselines (Section~\ref{sec:evaluation}).

\section{System}
\subsection{Causal future-activity predictor (FA Predictor)}
To support participant-relative action selection, the FA Predictor projects future speech activity from individual 16-kHz mono streams. Every 100~ms, it computes 84 causal features per participant: 40 mean log-mel values, 40 within-tick deltas, energy, energy relative to the loudest other channel, the latest complete Silero speech probability \citep{silero2021vad}, and a voiced flag. Parameters are shared across up to five participants without using speaker or language identity. The model consists of six causal residual Conv1D blocks (dilations 1--32) with a 12.7-second receptive field, followed by a cross-speaker Transformer layer and a linear head that predicts activity across four windows: 0--200, 200--600, 600--1200, and 1200--2000~ms. A target is positive if speech occupies at least half its window. Training uses binary cross-entropy, while mean Bernoulli entropy across the four horizons quantifies uncertainty in bits. A single model is trained on AMI English and AliMeeting Mandarin without transcripts or lexical input. Causality tests perturb future audio while keeping earlier outputs bit-identical.

\subsection{Action policies}
\textbf{Pseudo-agent protocol.} To connect speech activity projections with conversational decisions, each human participant is treated in turn as a pseudo-agent, with observed turn starts and backchannels serving as reference events. In this context, \waita{} signifies no action, BACKCHANNEL (BC) indicates a brief acknowledgment, and \speaka{} denotes a turn-entry opportunity. At deployment, a non-WAIT candidate can fire only when its participant is detected as silent and at least 1.5~s have elapsed since that participant's preceding fire.

\textbf{Gradient-boosted action policy (GB Policy).} The deployed GB Policy uses two independent gradient-boosting classifiers (\speaka{} vs.\ rest, \bc{} vs.\ rest) operating on 46 causal features derived from the FA Predictor's outputs (probabilities, per-horizon maxima and noisy-OR over other participants, slopes, lagged uncertainty, run lengths). Candidates are selected at $P_{\mathrm{SPEAK}}>0.30$ and $P_{\mathrm{BC}}>0.15$, with SPEAK taking precedence. Silence and refractory gates determine actual fires.

\textbf{Support-aligned temporal action policy (SA Policy).} To address the mismatch between training supervision and deployment states, the SA Policy uses a six-layer Transformer ($d{=}256$) encoding a 10-s window of 58 causal features. Training uses out-of-fold FA Predictor states from five meeting-grouped folds across 327 training meetings, avoiding in-sample predictor outputs. Support-aligned supervision adds targeted \waita{} labels for poorly represented post-agent-speech states encountered at deployment (713{,}092 added rows), keeping the architecture, features, and optimiser unchanged. Without this supervision, the Temporal Policy performed worse than the GB Policy (Appendix~\ref{app:dev}). Two extensions were also evaluated: SA + Audio, which incorporates a frozen XLS-R acoustic branch \citep{babu2021xlsr}, and SA + Text, which uses causal streaming ASR with Qwen2.5-0.5B semantic features \citep{qwen2025qwen25technicalreport}.

\subsection{Live interface}
\begin{figure*}[t]
  \centering
  \includegraphics[width=0.95\textwidth,trim=0 300 0 0,clip]{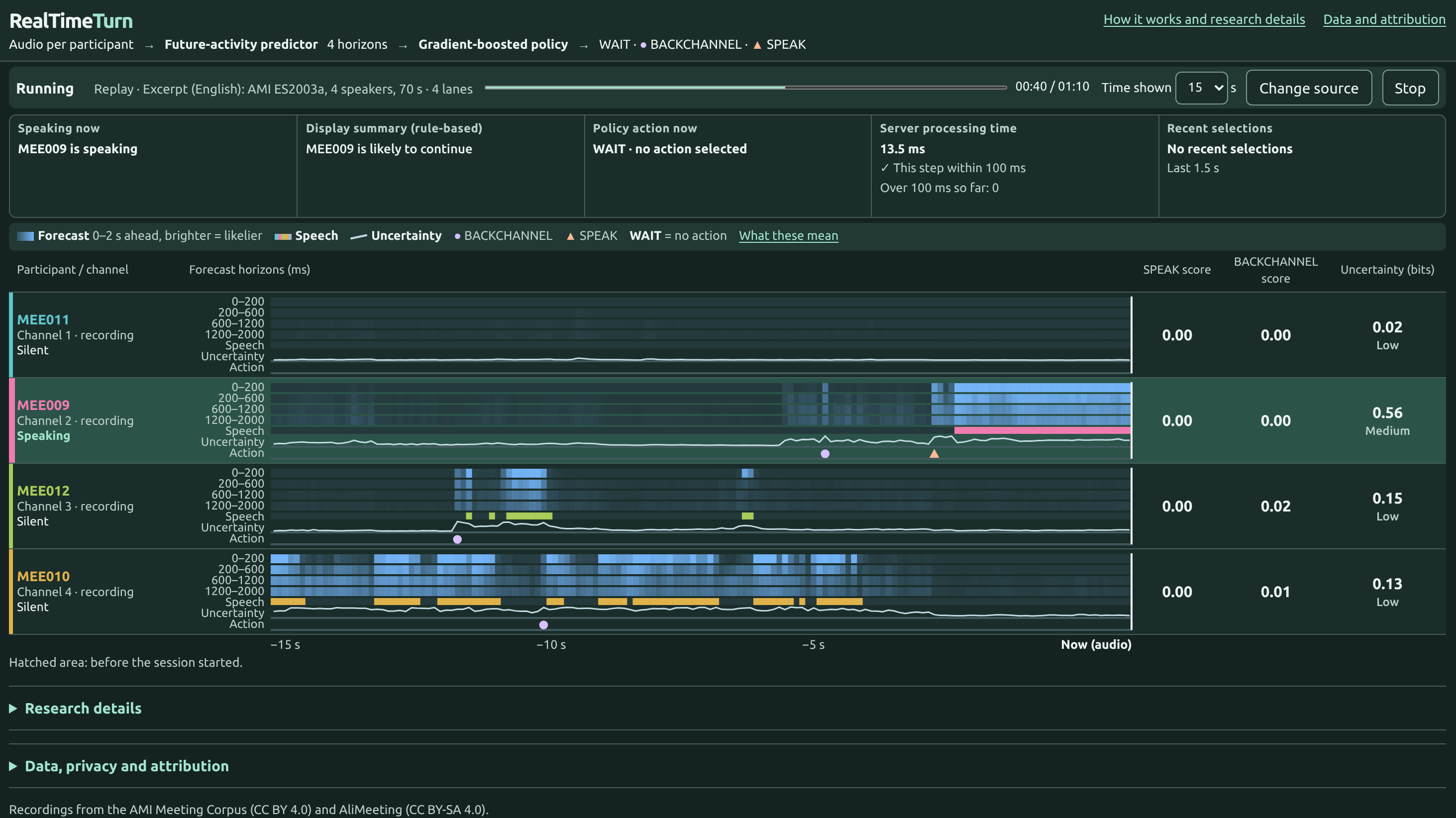}
  \caption{GB Policy replay of the English DEV excerpt (AMI ES2003a). Four projection rows per lane (brighter = likelier), speech, uncertainty, and BC (circle) and SPEAK (triangle) selections; the right edge marks playback position.}
\label{fig:ui}
\end{figure*}

To make the relationship between speech activity projections and action selection inspectable, the same 100-ms inference loop processes replay, microphone and hybrid sources. Each participant's timeline displays detected speech, four projections, entropy and fired actions (Figure~\ref{fig:ui}). Current policy scores and selected actions are distinguished from historical selections, with the replay axis ending at the browser audio position. Researchers can examine the projections preceding SPEAK or BC selections alongside the corresponding speech context. The interface displays selections, not judgements of correctness, and generates no speech. It runs locally and on CPU-only hosting, accepting one to four browser microphones, one per participant. A separate local interface reads USB microphones on the server machine.

\section{Evaluation}
\label{sec:evaluation}
\subsection{Data}
We use individual headset channels (16~kHz) from AMI \citep{carletta2005ami} (English, 3--5 speakers per meeting) and AliMeeting \citep{yu2022m2met} (Mandarin, 2--4 speakers), following the official partition assignments: 327 training meetings (119 AMI, 208 AliMeeting), 34 development meetings (26, 8), and 44 held-out meetings (24, 20).

\subsection{Protocol}
The SA Policy's training duration is determined using 287 training and 40 validation meetings. To maximise training data utilisation, the policy is then retrained on all 327 meetings for the selected number of epochs using out-of-fold FA Predictor states, with thresholds selected on the 34 development meetings. The GB Policy is fitted on these development meetings, which also serve for FA Predictor checkpoint selection but not parameter fitting (Appendix~\ref{app:fa}); GB development results use nested cross-fitting. Both policies are evaluated on 44 held-out meetings (88.65 pseudo-agent hours), with models, thresholds, and decoders frozen before evaluation and unchanged thereafter. These meetings also served for the FA Predictor's one-time evaluation and evaluation of an earlier policy version.

The primary metric is macro-F1 across SPEAK and BC within a 0--0.50~s anticipatory window: precision counts fires matching the first upcoming reference action, while recall counts contiguous reference opportunities reached by a fire. The plausibility-filtered evaluation retains high-confidence labels and overlap-shift states, masking ambiguous cases using onset timing, duration, and available dialogue-act or lexical annotations. The legacy evaluation uses broader corpus-event labels. A cut-in is a SPEAK fire while another speaker is active without a SPEAK or overlap-shift reference; a false start is a SPEAK fire without a SPEAK reference while others are silent. Missed openings equal one minus SPEAK recall. We report 95\% meeting-level bootstrap intervals (2{,}000 resamples), with 0.7 and 1.0~s windows treated descriptively. Applying the eligibility mask before refractory decoding yields 47.0 fires/hour for SA and 113.2 for GB. The emitted stream, masking only the agent's own speech, yields 118.7 and 256.6, respectively (Table~\ref{tab:test}, Emitted/h). Reporting both distinguishes evaluation performance from operational behaviour.

\subsection{FA Predictor}
To assess speech activity projection independently of action selection, Table~\ref{tab:pred} compares the FA Predictor with three simple rule baselines. Future-activity area under the precision--recall curve (AUPRC) exceeds that of the best rule on AMI (0.823 vs.\ 0.620) and AliMeeting (0.855 vs.\ 0.709), while shift/hold area under the ROC curve (AUROC) reaches 0.82--0.84 at 200--500~ms. Next-speaker accuracy exceeds chance on AMI. On AliMeeting, the interval [0.693, 0.906] includes chance (0.72), and the best rule reaches 0.792; therefore, no advantage is established. Single-seed development ablations suggest that log-mel features contribute most, as removing them reduces onset AUPRC by 0.04 on AMI and 0.06 on AliMeeting. Removing Silero or energy changes AUPRC by at most 0.003. These findings are specific to the tested ablations rather than general feature-importance estimates.

\begin{table*}[t]
\centering
\footnotesize
\setlength{\tabcolsep}{4pt}
\resizebox{\textwidth}{!}{%
\begin{tabular}{llccccccc}
\toprule
 & & & \multicolumn{4}{c}{Shift/hold AUROC @} & \multicolumn{2}{c}{Next-speaker top-1 @500~ms}\\
\cmidrule(lr){4-7}\cmidrule(lr){8-9}
Corpus (meetings) & Model & AUPRC [95\% CI] & 0~ms & 200~ms & 500~ms & 1000~ms & Accuracy [95\% CI] & Chance\\
\midrule
AMI (24) & FA Predictor & \textbf{.823} [.802, .843] & \textbf{.781} & \textbf{.822} & \textbf{.842} & \textbf{.835} & \textbf{.620} [.588, .650] & .34\\
 & Best rule baseline & .620 & .521 & .530 & .517 & .546 & .514 & \\
\midrule
AliMeeting (20) & FA Predictor & \textbf{.855} [.835, .875] & \textbf{.828} & \textbf{.838} & \textbf{.838} & \textbf{.831} & .811 [.693, .906] & .72\\
 & Best rule baseline & .709 & .458 & .501 & .508 & .508 & .792 & \\
\bottomrule
\end{tabular}}
\caption{Held-out FA Predictor results (single evaluation after freezing). Best rule baseline: best of speaker-change, release+$k$ and silence-threshold rules per column.}
\label{tab:pred}
\end{table*}

\begin{table*}[t]
\centering
\footnotesize
\setlength{\tabcolsep}{3.4pt}
\resizebox{\textwidth}{!}{%
\begin{tabular}{lcccccccc}
\toprule
Policy & SPEAK F1 & BC F1 & Macro-F1 [95\% CI] & Cut-ins/h & False starts/h & Missed open & Legacy macro-F1 & Emitted/h\\
\midrule
GB Policy (demo) & .462 & .195 & .329 [.297, .358] & 3.67 & 16.90 & \textbf{.542} & \textbf{.305} & 256.6\\
SA Policy        & \textbf{.509} & \textbf{.228} & \textbf{.369} [.327, .402] & \textbf{1.06} & \textbf{4.06} & .612 & .262 & 118.7\\
\midrule
SA $-$ GB (paired) & $+.047$ & $+.033$ & $+.040$ [.018, .061] & $-2.61$ & $-12.84$ & $+.070$ & $-.042$ [$-.055$, $-.028$] & \\
\bottomrule
\end{tabular}}
\caption{Held-out policy evaluation (44 meetings), plausibility-filtered 0--0.50~s window unless noted. Intervals: 95\% meeting-level bootstrap; paired row: SA minus GB.}
\label{tab:test}
\end{table*}

\begin{figure*}[t]
  \centering
  \includegraphics[width=0.97\textwidth]{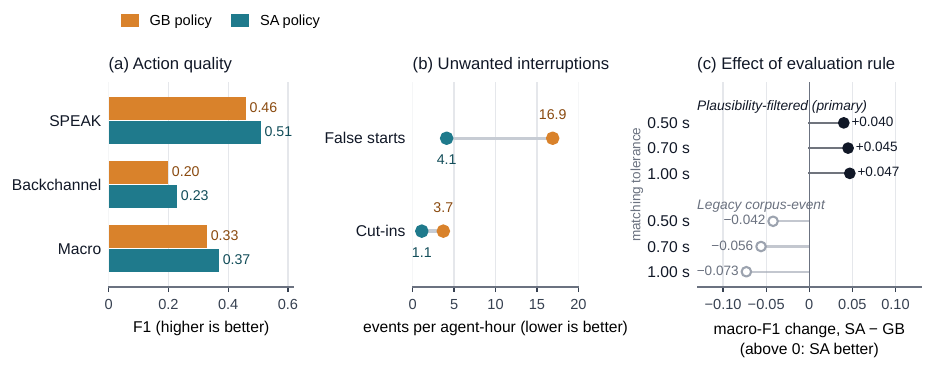}
  \caption{Held-out policy comparison: (a) action F1, (b) cut-ins and false starts per agent-hour, (c) paired macro-F1 differences across lead windows and reference definitions.}
\label{fig:test}
\end{figure*}

\subsection{Action policies}
Under the primary evaluation, SA improves SPEAK, BC, and macro-F1 (Table~\ref{tab:test}, Figure~\ref{fig:test}), with 71\% fewer cut-ins and 76\% fewer false starts per hour. However, it emits fewer actions and misses more openings (0.612 vs.\ 0.542). Its macro-F1 advantage persists at 0.7 and 1.0~s, whereas the legacy evaluation favours GB (paired SA minus GB $-0.042$, CI $[-0.055,-0.028]$). The reference-event definition therefore influences which policy appears preferable. On development meetings, the Temporal Policy alone reduced macro-F1 from 0.273 to 0.167, while support-aligned supervision raised it to 0.306. SA + Audio gained 0.003 (interval spanning zero) but did not meet its predefined promotion criteria; SA + Text performed worse than SA and failed its runtime requirement (Appendix~\ref{app:dev}). These findings concern the tested extensions rather than the broader utility of acoustic or linguistic evidence.

\subsection{Blind human rating}
\begin{figure*}[t]
  \centering
  \includegraphics[width=0.96\textwidth]{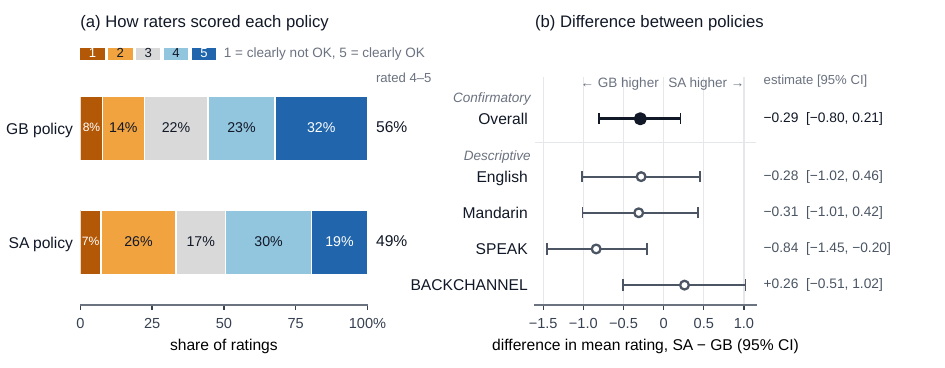}
  \caption{Blind rating study (12 raters, 360 ratings): (a) rating distribution, (b) SA-minus-GB mean differences with 95\% crossed meeting $\times$ rater bootstrap intervals. Only the overall row is confirmatory.}
\label{fig:human}
\end{figure*}

To examine whether automatic gains translate into perceived conversational appropriateness, we sampled 120 eight-second clips from 39 held-out meetings (60 per policy; 15 per policy--language--action cell; Figure~\ref{fig:human}). Clips mix all participants except the imagined agent and end at an emitted decision, without plausibility filtering. Twelve raters (six per language), blind to policy identity, each assessed 30 clips after four practice clips (three ratings per clip), judging on a 1--5 scale whether an extra participant could appropriately speak or backchannel. The analysis plan was finalised after data collection, before conducting between-policy comparisons, and was not preregistered. 

\begin{table}[t]
\centering
\footnotesize\setlength{\tabcolsep}{1.8pt}
\resizebox{\columnwidth}{!}{%
\begin{tabular}{lccc}
\toprule
 & GB Policy & SA Policy & SA $-$ GB [95\% CI]\\
\midrule
Mean rating (1--5) & 3.58 & 3.28 & $-0.29$ [$-0.80$, $0.21$]\\
Rated OK (4--5) & .556 & .494 & $-.061$ [$-.262$, $.125$]\\
Rated not OK (1--2) & .222 & .333 & $+.111$ [$-.079$, $.306$]\\
\bottomrule
\end{tabular}}
\caption{Human ratings (360); primary outcome: no reliable difference.}
\label{tab:human}
\end{table}

GB has a higher point estimate and 10 of 12 raters rated it higher on average (one tied). However, the primary mean-difference interval includes zero (Table~\ref{tab:human}), establishing neither preference nor equivalence. Agreement was moderate (Krippendorff's $\alpha=0.48$ \citep{krippendorff2011alpha}; 80\% of rater pairs within one point). Descriptively, SA SPEAK ratings were lower ($-0.84$, CI $[-1.45,-0.20]$) in both languages; BC differences were uncertain ($+0.26$, CI $[-0.51,1.02]$). These subgroup findings remain exploratory. Without an established advantage in perceived appropriateness, the demonstration retains GB.

\subsection{Timing}
\label{sec:timing}
To assess real-time feasibility, Table~\ref{tab:timing} measures local decision latency from the nominal arrival of a 100-ms chunk's last sample to the completed decision, including feature extraction, FA Predictor, GB Policy, and engine overhead. On paced four-participant replay (5~min per corpus), the Linux PC achieves a median latency of 27.2~ms with no misses in 6{,}000 steps. The Apple M4 MacBook achieves a median of 13.5~ms with six deadline misses (all AliMeeting; maximum 184~ms). On the PC, the FA Predictor accounts for a median of 24.2~ms (8--10~ms unpaced, consistent with CPU frequency scaling). The undeployed SA Policy alone requires 0.81~ms at the median on an RTX~4070. Streaming and offline decisions agree across all 36{,}000 tested steps. Measurements exclude speech synthesis, network transport, and microphone buffering. Hosted server and playback-clock measurements are reported separately in Appendix~\ref{app:hosted}.

\begin{table}[t]
\centering
\footnotesize
\setlength{\tabcolsep}{1.8pt}
\begin{tabular}{lcccccc}
\toprule
Machine (CPU) & Steps & Median & p95 & p99 & Max & Miss\\
\midrule
i7-12700 (Linux) & 6000 & 27.2 & 28.3 & 32.1 & 42.2 & 0\\
Apple M4 (macOS) & 6000 & 13.5 & 26.4 & 32.3 & 184.0 & 6\\
\bottomrule
\end{tabular}
\caption{CPU decision latency (ms), 100-ms deadline; paced four-participant replay of 5~min each from AMI ES2003a and AliMeeting R8001\_M8004. All steps counted. Hardware and compute details in Appendix~\ref{app:timing}.}
\label{tab:timing}
\end{table}

\section{Demonstration}
\rtt{} is intended for conversational AI researchers and spoken-dialogue developers who need to examine when a policy proposes or selects an action. The \href{https://ruddy-realtimeturn.hf.space/}{browser demonstration} requires no account and offers Replay, Live + Replay (browser microphones beside one recorded participant) and Live (one to four browser microphones, one participant each). Its 1{,}126 library options span 405 meetings (44 complete held-out recordings and five-minute TRAIN/DEV windows), plus two 70-s development excerpts. Start, duration and channels are selectable. In Figure~\ref{fig:ui}, earlier SPEAK and BC selections remain on the timeline while MEE009 is speaking, and the current action is WAIT. This separation permits inspection of timing without mistaking history for the current decision. Replays recompute outputs from an empty state and are illustrative, not evaluation evidence.

The Apache-2.0 code is maintained in a currently private \href{https://github.com/Ruddy202/RealTimeTurn}{GitHub repository}. The \href{https://doi.org/10.5281/zenodo.24853541}{public Zenodo record} describes the frozen weights (CC BY-SA 4.0) and standalone installation package. File downloads require authorised access. A self-contained installation package (Linux and macOS) runs the same interface locally with the frozen inference weights, both excerpts and four 90-s held-out examples, and checks its decisions against reference outputs. A narrated \href{https://youtu.be/NlVddXWWJaI}{demonstration video} (2:23) shows all three modes.

\section{Discussion and Limitations}
The results support participant-level projection and support-aligned supervision, although improvements in automatic action metrics did not establish greater perceived conversational appropriateness. Backchannel selection remains challenging (SA F1 0.23), and SA misses approximately 61\% of openings. The small human study assesses isolated decisions rather than interactive behaviour, while single-seed training limits conclusions about training variability. The system requires separate audio channels for up to five participants; shared-microphone separation, cross-talk, echo and speech generation remain unvalidated. Hosted reproducibility is established at the action level, not bitwise (Appendix~\ref{app:hosted}). Moreover, detected silence does not establish floor release: detection latency and within-turn pauses can trigger SPEAK for the current floor holder, as in three of 14 SPEAK fires across two illustrative excerpts (not a corpus-wide rate). Future work should distinguish floor retention from turn-entry opportunities and evaluate actions in live interaction.

\section*{Acknowledgements}
We thank Catherine P. Turra for system testing, validation and preliminary evaluations, and the evaluators for their contributions. Generative AI tools were used to support research implementation and manuscript preparation. The authors reviewed the outputs and take full responsibility for the work.

\section*{Ethics Statement}
AMI is released under CC BY 4.0 and AliMeeting under CC BY-SA 4.0. Two demonstration excerpts are distributed with the code, while the browser demonstration streams recordings from restricted storage (44 complete held-out meetings and five-minute windows of the others), with attribution under the respective licences. The complete corpora are not redistributed, and selected demonstration recordings were screened for potentially sensitive personal content. Conversational appropriateness was assessed by evaluators who reported competence in the language of the clips, participated voluntarily, and provided anonymised ratings.

The local application processes audio on the user's machine, logs only numerical states by default, and requires explicit participant consent for recording. The hosted demonstration streams microphone audio over an encrypted connection for in-memory processing without application storage. Microphone modes require consent from everyone audible, while the hosting provider's connection handling remains outside the authors' control. Actions are presented as inspectable selections rather than autonomous behaviour.

\bibliography{realtimeturn}

\appendix
\section{Action-policy development (development meetings)}
\label{app:dev}
\begin{table}[h]
\centering
\footnotesize
\setlength{\tabcolsep}{1.5pt}
\begin{tabular}{lcccccc}
\toprule
Policy & SPEAK & BC & Macro & Legacy & Cut-in & FS\\
\midrule
GB Policy & .400 & .145 & .273 & \textbf{.250} & 3.09 & 20.03\\
Temporal Policy & .228 & .106 & .167 & .106 & \textbf{.21} & \textbf{.59}\\
\textbf{SA Policy} & .432 & .181 & .306 & .207 & .85 & 3.71\\
SA + Audio & \textbf{.436} & \textbf{.183} & \textbf{.309} & .221 & 1.03 & 3.79\\
SA + Text & .428 & .170 & .299 & .192 & 1.06 & 3.95\\
\bottomrule
\end{tabular}
\caption{Development results (34 meetings), plausibility-filtered 0--0.50~s window. SPEAK, BC, Macro: F1; Legacy: corpus-event macro-F1; Cut-in, FS (false starts): events/hour. Best values in bold.}
\end{table}

SA + Audio achieves marginally higher macro-F1 than SA ($+0.003$, CI $[-0.018,0.026]$) but fails predefined backchannel, missed-opening and robustness criteria. SA + Text reduces macro-F1 ($-0.007$, CI $[-0.015,-0.0003]$) and fails the runtime requirement at higher concurrency.

\textbf{FA Predictor checkpoint selection.}\label{app:fa}
The FA Predictor was trained on 327 meetings for 24{,}000 iterations using a single random seed. Checkpoints were evaluated every 500 iterations on 34 development meetings using binary cross-entropy, with minimum loss (0.2357) at iteration 18{,}000. The longer run met the predefined selection criteria over the 8{,}000-iteration reference: lower loss, higher onset AUPRC and higher shift/hold AUROC. Held-out evaluation followed checkpoint freezing and did not influence selection.

\section{Rating study details}
\label{app:human}
Each 8-s audio clip (16~kHz) combined the audio channels of all recorded participants except that of the designated pseudo-agent and ended at the time of the selected action. Decisions from both policies within 0.5~s of the same meeting and action were excluded as near duplicates, with at most four clips per meeting. Clip identifiers were anonymised and policy identities concealed from raters. The assignment followed balanced incomplete blocks within each language (six raters $\times$ 30 clips $=$ 60 clips $\times$ 3 ratings). The raters received four practice clips with reviewer guidance and could respond only after hearing the full clip. The ``I cannot tell'' option was never used. All 12 raters completed the study (366 saved answers, including six revisions); analysis used their latest responses. Using first responses yielded $-0.32$. The language-by-action differences (SA minus GB; 90 ratings per cell) were EN SPEAK $-0.87$, EN BC $+0.31$, ZH SPEAK $-0.82$ and ZH BC $+0.20$. All confidence intervals spanned zero; these comparisons are descriptive.

\section{Browser deployment}
\label{app:hosted}
An AudioWorklet streams 16-kHz, 20-ms microphone packets over a secure WebSocket. The server assembles 100-ms ticks and initialises a fresh engine per session. Inference artifacts (FA Predictor, GB Policy, feature statistics) and lossless FLAC recordings are retrieved from private repositories at pinned revisions and verified against the frozen artifacts and audio manifests, respectively. Model, frontend, and policy code are unchanged repository copies. The CPU-only, 2-vCPU container serves one session at a time (replay 300~s, microphone 120~s). Single-microphone input adds a silent lane, on which the multiparty-trained policy rarely acts.

\textbf{Recording library.} The 361 TRAIN/DEV meetings contribute three five-minute windows each (start, middle, end; one withheld), labelled by partition (Appendix~\ref{app:fa}). We excluded held-out meetings from final policy fitting and selection, although earlier evaluations reused them.

\textbf{Agreement with the local engine.} (i)~Checkpoint integrity: hosted artifacts match the frozen originals. (ii)~Repeated-run determinism: two hosted and two local replays of the Mandarin excerpt were bit-identical within each environment. (iii)~Action agreement: using 1{,}600-sample chunks, candidate, fired, and final actions and voice flags matched the local engine at every step across two 700-step replays and 300 generated-audio steps, independently reproduced over 1{,}400 replay and 200 live steps. (iv)~Numerical agreement: in the excerpt replays, forecast and uncertainty differences were at most $5.4{\times}10^{-6}$. Policy probabilities differed only at Mandarin steps 255 and 572 (zero-based), by $1.047{\times}10^{-3}$ and $6.6{\times}10^{-4}$, respectively. The former exceeded the $10^{-3}$ tolerance because CPU-backend arithmetic moved forecasts across tree splits; disabling oneDNN locally removed this discrepancy. Cross-environment agreement is therefore action-level, not bitwise.

\textbf{Hosted timing.} Server-side decision time was measured from the scheduled tick during replay or receipt of the last packet during live streaming. Across 70--300-s replays, browser Live sessions with a simulated device, and paced generated-audio sessions, median decision times ranged from 16 to 37~ms and maxima from 31 to 82~ms. No step exceeded 100~ms over 8{,}000 steps without injected stalls. An earlier 120-s browser Live session recorded one 115-ms step in 1{,}200; two non-browser first-step misses occurred when audio arrived before the server's running notification. The server accommodates microphone delays up to 1~s, including queue waits in decision time; longer stalls terminate sessions. Over a 300-s replay, displayed-step alignment relative to the browser audio output clock ranged approximately from $-14$ to $+7$~ms (5th--95th percentile; median $-2$~ms; drift 0.04~ms/min). Device output latency (e.g., Bluetooth) is not always reported to the browser. Measurements exclude network transport, microphone-to-playback alignment, concurrent users, and wake-up after idle.

\section{Installation package and local timing}
\label{app:package}
\textbf{Installation and verification.} The package includes the inference modules and frozen GB Policy configuration. It requires Python 3.11 or 3.12 and Chrome, but no corpus, account or network connection after installation. It was tested on Linux x86-64 (Ubuntu 22.04) and Apple M4 (macOS 26.7). Artifact integrity is verified at startup. A verification script checks recording integrity and requires identical actions and policy probabilities within $10^{-3}$ of stored references over a 300-step four-participant test sequence. It also replays 10~s of the test sequence and each recording through the command-line server. Verification passed on both platforms. Deadline misses depend on machine load: 0 (Linux) and 16 (M4) of 700 replay steps exceeded 100~ms during verification, separate from the paced benchmark in Table~\ref{tab:timing}. Instrumented reruns attribute similar delays to operating-system scheduling rather than increased computation.

\textbf{Demonstration recordings.} Recordings were selected using voice-activity labels, not model outputs, and transcripts were screened for names, contact details and personal statements. The two 70-s four-participant development excerpts contain speaker changes, overlapping short utterances and pauses. The four 90-s held-out examples (English: four and three participants; Mandarin: three and two) were selected on a 4-s grid between 300~s after the meeting start and 30~s before its end. Each contains at least 3~s of speech per participant and maximises the mean percentile rank of four activity descriptors within its category.

\textbf{Warm-up.} The FA Predictor's 12.7-s receptive field exceeds the 10-s lead-in. Excerpts start on the 512-sample voice-activity window grid and reproduce the corresponding 70-s isolated segments exactly, but may differ from continuous replay from the meeting start. Across 600 evaluation steps, fired actions differed at 0 English steps (9 vs.\ 9 fires) and 7 Mandarin steps (31 vs.\ 32). English forecast differences reached 0.65 within the first 20~s and decreased to at most 0.004 after 30~s; Mandarin differences of approximately 0.2 persisted late in the window.

\textbf{Local timing setup.}\label{app:timing} Both machines use single-threaded CPU inference. Median FA Predictor and policy times were 24.2~ms and 3.0~ms on the PC (Intel i7-12700, Linux, default power settings), and approximately 5.5~ms and 5.0--7.5~ms on the MacBook Pro (16~GB, Python 3.12, PyTorch 2.11). The latter's six deadline misses (110--184~ms) occurred at isolated AliMeeting steps on a non-isolated machine.

\end{document}